\documentclass[letterpaper, 10 pt, conference]{ieeeconf}  

\IEEEoverridecommandlockouts                              

\usepackage{graphicx}
\graphicspath{ {./figures/} }
\graphicspath{ {./authors/} }
\usepackage{amsmath,amsfonts}
\usepackage{array}
\usepackage[caption=false,font=normalsize,labelfont=sf,textfont=sf]{subfig}
\usepackage{url}
\allowdisplaybreaks
\usepackage{url}
\usepackage{xcolor}
\usepackage{verbatim}
\usepackage{booktabs}
\usepackage{multirow}
\usepackage{acronym}
\usepackage{algorithm}
\usepackage{algpseudocode}
\usepackage{diagbox}
\usepackage{cite}
\usepackage{makecell}
\usepackage{paralist}
\usepackage{array}
\usepackage{textcomp}
\usepackage{stfloats}
\usepackage{cancel}
\usepackage[percent]{overpic}
\usepackage{pict2e}
\usepackage[normalem]{ulem}
\usepackage{gensymb}
\usepackage{booktabs}
\usepackage{makecell}

\usepackage{todonotes}
\usepackage{circuitikz}
\usepackage{pgfplots}
\usepackage{pgfplotstable}
\usetikzlibrary{
    calc,       
    pgfplots.groupplots,
}
\pgfplotsset{compat=1.18}

\definecolor{Yellow}{rgb}{1,0.9,0.7}
\definecolor{Pink}{rgb}{1,0.85,0.85}
\definecolor{AntiqueWhite}{rgb}{0.9,0.9,0.9}

\newcommand{\NOTE}[1]%
{
\noindent
\fboxsep=2mm\fcolorbox{black}{AntiqueWhite}{\parbox{0.90\columnwidth}
{\textbf{NOTE: } #1}
}
}

\acrodef{DVFS}[DVFS]{Dynamic Voltage/Frequency Scaling}
\acrodef{QoS}[QoS]{Quality of Service}
\acrodef{QoE}[QoE]{Quality of Experience}
\acrodef{LLM}[LLM]{Large Language Model}
\acrodef{VLA}[VLA]{Vision-Language-Action}
\acrodef{LLMs}[LLMs]{Large Language Models}
\acrodef{VLM}[VLM]{Vision-Language Model}
\acrodef{NLP}[NLP]{Natural Language Processing}
\acrodef{MLLM}[MLLM]{Multimodal Large Language Model}
\acrodef{ML}[ML]{Machine Learning}
\acrodef{E2E}[E2E]{End-to-End}
\acrodef{MSE}[MSE]{Mean Squared Error}
\acrodef{CE}[CE]{Cross-Entropy}
\acrodef{LoRA}[LoRA]{Low-Rank Adaptation}
\acrodef{QA}[QA]{Question-Answer}
\acrodef{SOC}[SOC]{State Of Charge}
\acrodef{SOH}[SOH]{State Of Health}
\acrodef{DLA}[DLA]{Deep Learning Accelerator}
\acrodef{EPT}[EPT]{Energy Per Tokens}
\acrodef{TTFT}[TTFT]{Time To First Token}
\acrodef{TPOT}[TPOT]{Time Per Output Token}
\acrodef{FLOPs}[FLOPs]{Floating Point Operations}
\acrodef{KV}[KV]{Key-Value}
\acrodef{RL}[RL]{Reinforcement Learning}
\acrodef{DRAM}[DRAM]{Dynamic Random Access Memory}
\acrodef{QoE}[QoE]{Quality of end-user Experience}
\acrodef{PPO}[PPO]{Proximal Policy Optimization}
\acrodef{DQN}[DQN]{Deep Q-Networks}
\acrodef{SAC}[SAC]{Soft Actor-Critic}
\acrodef{AMR}[AMR]{Autonomous Mobile Robot}
\acrodef{GPU}[GPU]{Graphics Processing Unit}
\acrodef{CPU}[CPU]{Central Processing Unit}
\acrodef{RAM}[RAM]{Random Access Memory}
\acrodef{HIL}[HIL]{Hardware-in-the-Loop}
\acrodef{EDP}[EDP]{Energy-Delay Product}

\begin{document}

\title{\LARGE \bf
VLA-HIL: Hardware-Aware Closed-Loop Evaluation of \\
VLA Policies on Embedded Platforms
}

\author{Chen Wu$^{1}$, Amirhossein Nourian$^{1}$, Yubai Wei$^{1}$, and Hashem~Haghbayan$^{1}$
\thanks{$^{1}$Chen Wu, Amirhossein Nourian, Yubai Wei, and Hashem~Haghbayan are with Autonomous System Laboratory (ASL), University of Turku, 20500, Turku, Finland.
{\tt\small \tt\small chenwu@utu.fi, \tt\small amirhossein.nourian@utu.fi, \tt\small yubwei@utu.fi, \tt\small mohhag@utu.fi}}%
}

\maketitle
\begin{abstract}

\ac{VLA} models provide a unified interface for translating visual observations and natural-language instructions into robot manipulation.
However, deploying \ac{VLA} models on resource-constrained embedded platforms introduces computational and timing constraints that can affect closed-loop task performance.
Evaluating inference efficiency alone is therefore insufficient to characterize their behavior during robotic execution.
We propose \textit{VLA-HIL}, a closed-loop \ac{HIL} framework that integrates physical embedded computing hardware with physics-based robotic simulation.
The framework enables joint evaluation of inference latency, energy consumption, task success, motion smoothness, and collision occurrence under realistic hardware constraints.
We implement \textit{VLA-HIL} using NVIDIA Isaac Sim and
evaluate SmolVLA on grasping and pushing tasks with
an NVIDIA Jetson Orin NX, including different CPU-GPU
frequency configurations and a high-performance hardware baseline.
Experimental results demonstrate the importance of jointly evaluating computational efficiency, hardware constraints, and robotic task outcomes when deploying VLA policies on embedded platforms.
The source code is available at 
\textcolor{magenta}
{\url{https://github.com/DufreWu/VLA_HIL}}
\end{abstract}

\section{Introduction}
\acf{VLA} models have emerged as a promising approach to
robotic control, translating visual observations,
proprioceptive states, and natural-language instructions
into robot actions~\cite{zhang2024vision}.
As these models grow in capability and computational
complexity, efficient inference becomes increasingly
important for deployment on resource-constrained
embedded platforms~\cite{guan2025efficient,fang2025sqap,yang2026realtime,jiang2026better}.
However, the performance of a deployed \ac{VLA} policy
depends not only on action prediction accuracy but also
on the timing of its interaction with the physical system.
Furthermore, inference delays can increase the time between observation
acquisition and action execution, potentially affecting
control responsiveness, motion consistency, and task
reliability.

\begin{figure}[ht]
    \centering
    \includegraphics[width=0.85\linewidth]{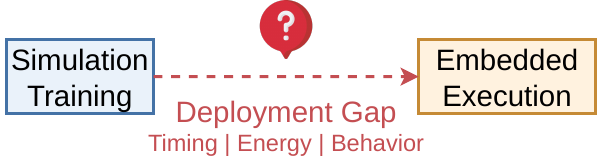}
    \caption{The simulation-to-deployment gap: hardware constraints affect inference timing, energy consumption, and closed-loop robotic behavior.}
    \label{fig:deployment_gap}
\end{figure}

As illustrated in Fig.~\ref{fig:deployment_gap}, a gap exists between simulation-based evaluation and embedded deployment of \ac{VLA} models.
While high-performance computing platforms can support low-latency inference, embedded platforms operate under limited computational and energy budgets.
These hardware constraints can increase inference latency and affect the timing of action execution, potentially degrading closed-loop task performance and motion consistency.
Consequently, inference efficiency alone is insufficient to characterize the behavior of \ac{VLA} policies during robotic execution.

Recent studies have investigated efficient \ac{VLA}
inference through model compression, computational
redundancy reduction, and more efficient action
representations~\cite{fang2025sqap,jiang2026better,
xu2025vlacache,pertsch2025fast}.
Although these techniques aim to reduce inference
overhead, improvements in computational efficiency
do not necessarily translate into better closed-loop
task performance.
In particular, hardware-dependent inference latency
and execution scheduling can influence action timing,
task completion, and motion smoothness.
Therefore, evaluating \ac{VLA} deployment requires
a methodology that captures both hardware-level
computational behavior and its consequences for
robotic execution.

To address this gap, we propose \textit{VLA-HIL}, a closed-loop \ac{HIL} framework for hardware-aware evaluation of \ac{VLA} policies on embedded computing platforms.
\textit{VLA-HIL} integrates a physical embedded
computing board with an NVIDIA Isaac Sim environment,
enabling robotic policies to interact with simulated
robot dynamics through a closed perception--action loop.
Visual observations and robot states are transmitted
to the computing board for \ac{VLA} inference, while
predicted actions are returned to the simulator
for execution.
The framework jointly evaluates inference latency,
energy consumption, task success, completion time,
motion smoothness, and collision occurrence under
different hardware operating configurations.
We demonstrate the framework using SmolVLA on
an NVIDIA Jetson Orin NX for robotic grasping
and pushing tasks. In addition to characterizing inference-level latency--energy trade-offs, we investigate how
representative CPU-GPU frequency configurations
affect closed-loop task performance.
The evaluation results reveal substantial differences in
task reliability across hardware configurations,
highlighting the importance of evaluating
computational efficiency together with
closed-loop robotic behavior.

The main contributions of this paper are as follows:
\begin{itemize}
    \item We present \textit{VLA-HIL}, a closed-loop
    \ac{HIL} framework that integrates physical
    embedded computing hardware with simulated
    robot dynamics and sensor feedback for
    evaluating \ac{VLA} deployment.
    \item We establish a hardware-aware evaluation
    methodology that jointly measures inference
    latency, energy consumption, task performance,
    motion smoothness, and collision occurrence
    under different hardware operating conditions.
    \item We experimentally characterize the
    inference efficiency and closed-loop performance
    of SmolVLA on the Jetson Orin NX under different
    CPU-GPU frequency configurations, revealing
    trade-offs between computational power,
    energy efficiency, and task reliability.
\end{itemize}

\section{Preliminaries}
\subsection{VLA Deployment}
\ac{VLA} models generate robot actions from visual observations, proprioceptive states, and natural-language
instructions.
During deployment, the model processes these inputs on an onboard computing platform and produces an action chunk --a sequence of robot joint-position commands.
The predicted actions are executed at a predefined control frequency, while new observations are acquired to update subsequent predictions.
On resource-constrained hardware, inference delays introduce misalignment between the observation used for prediction and the robot state at execution time, affecting motion consistency and closed-loop stability.

\subsection{Evaluation Metrics for VLA Deployment} \label{sec:pre_metrics}

\subsubsection{Closed-loop Performance}
Closed-loop performance reflects the ability of a deployed
\ac{VLA} policy to execute robotic tasks efficiently while
maintaining smooth and consistent motion.
Inference delays and discontinuities between predicted action
chunks may increase task execution time and introduce
abrupt changes in robot motion.
Therefore, we consider two metrics:

\noindent \textbf{Task Completion Time (\texttt{TCT}):} The   elapsed wall-clock time from task initiation to successful completion, reflecting the overall execution efficiency. 
\begin{equation}
    \mathrm{TCT}=t_{\mathrm{end}}-t_{\mathrm{start}}
\end{equation}
where $t_{\mathrm{start}}$ and $t_{\mathrm{end}}$ denote the task start and completion timestamps, respectively.
A smaller \texttt{TCT} indicates higher task
execution efficiency and a shorter operating duration.

\noindent \textbf{Average Joint Jerk (\texttt{AJJ}):} The average root-mean-square jerk across the robot arm joints, quantifying motion smoothness and temporal consistency. The \texttt{AJJ} is calculated as:
\begin{equation}
    \mathrm{AJJ} = \frac{1}{J}\sum_{j=1}^{J} \sqrt{\frac{1}{N}\sum_{k=1}^{N} \left(\dddot{q}_j[k]\right)^2}   
\end{equation}
where $J$ is the number of robot arm joints, $N$ denotes the number of samples, and $\dddot{q}_j[k]$ represents the jerk of joint $j$ at sample $k$.

\subsubsection{Computational Efficiency}
Computational efficiency characterizes the inference
performance and energy consumption of \ac{VLA} models
on resource-constrained embedded platforms.
We consider the following metrics:

\noindent\textbf{Inference Latency (\texttt{IL}):} The time required by the onboard computing platform to generate an action chunk from a given observation, excluding communication overhead. 
\begin{equation}
    \mathrm{IL}=\frac{1}{M}\sum_{m=1}^{M}
    (t_m^{\mathrm{end}}-t_m^{\mathrm{start}})   
\end{equation}
where $M$ denotes the number of inference requests.
A smaller \texttt{IL} indicates faster onboard
inference and potentially improved control responsiveness.

\noindent\textbf{Energy-Delay Product (\texttt{EDP}):}
\ac{EDP} is a composite metric widely used to evaluate the trade-off between energy consumption and computational latency in computing systems~\cite{aly2015energy}.
Let $L_i$ be the measured inference latency of call $i$ and $E_i$ the energy attributed to that call by the benchmark. We compute the reported mean latency $\overline{L}$, mean energy per inference $\overline{E}$, and energy-delay product as
\begin{equation}
\mathrm{EDP} = \frac{1}{N}\sum_{i=1}^{N} E_iL_i,
\label{eq:inference_edp}
\end{equation}
where $L_i$ is expressed in seconds for the \ac{EDP} calculation.
Reported energy and average power are taken from the benchmark output; we do not infer them from task execution time.

\section{Related Work}
\subsection{\ac{VLA} Models for Robotic Control}
\ac{VLA} models integrate visual observations and language instructions into robot action generation~\cite{zawalski2024robotic,zhao2025cot,brohan2023rt,black2024pi0,kim2024openvla,wei2026can}.
RT-2~\cite{brohan2023rt} represents actions as tokens and jointly fine-tunes vision-language models on robotic demonstrations and vision-language tasks, enabling the transfer of semantic knowledge to robotic control.
$\pi_{0.5}$~\cite{intelligence2025pi} and $\pi_0$~\cite{black2024pi0} combine a pretrained vision-language model with a flow-matching architecture for continuous action generation across multiple robot embodiments. OpenVLA~\cite{kim2024openvla} provides an open-source generalist policy and demonstrates adaptation to new manipulation tasks through parameter-efficient fine-tuning.
For deployment, their capabilities must also be assessed together with the timing and resource constraints of the execution platform.
VLA-HIL addresses this evaluation problem by coupling a deployed policy with simulated robot dynamics in a closed feedback loop.

\subsection{Onboard Deployment of \ac{VLA} Models}
Onboard deployment motivates reducing the memory footprint and computational cost of \ac{VLA} inference.
TinyVLA~\cite{wen2025tinyvla} combines a compact pretrained multimodal backbone with a diffusion policy decoder to achieve faster inference and improved data efficiency.
VLA-Cache~\cite{xu2025vlacache} exploits temporal redundancy by reusing cached representations of minimally changed visual tokens while selectively recomputing task-relevant information.
EfficientVLA~\cite{yang2026efficientvla} combines language-module layer pruning, task-aware visual token selection, and intermediate-feature caching in the diffusion action head.
At the action-representation level, FAST~\cite{pertsch2025fast} introduces compression-based tokenization using the discrete cosine transform, enabling compact representations of high-frequency action sequences. 
These methods address different sources of computational cost and facilitate resource-constrained deployment.
However, they may also alter closed-loop behavior: reduced latency can improve responsiveness, while approximation errors or information loss may compromise motion accuracy and safety.
VLA-HIL jointly characterizes these effects by measuring execution timing, task performance, and safety violations on the intended deployment hardware.

\subsection{\ac{HIL} Evaluation and Safe Deployment}
\ac{HIL} testing provides a means to assess robotic controllers with physical computing or communication components connected to simulated robot dynamics. Lyu \emph{et al.}~\cite{lyu2022impacts} proposed a network HIL framework to study how wireless communication latency and reliability affect mobile-robot coordination and manipulator teleoperation. Liu \emph{et al.}~\cite{liu2024design} developed an HIL system that couples an onboard ROV controller to simulated vehicle dynamics and environments for controller verification. More recently, Meyers and Mangelson~\cite{meyers2025holooceanhil} demonstrated ROS~2-based HIL evaluation in HoloOcean, exchanging simulated sensor observations and hardware-generated control commands and comparing simulations with field trials. These studies establish the value of HIL for validating embedded controllers and communication effects before field deployment.

For VLA-based robotic control, complementary work addresses policy safety and execution timing. SafeVLA~\cite{zhang2026safevla} incorporates safety constraints into policy optimization, whereas Jetson-PI~\cite{yang2026jetson} investigates asynchronous inference and observation--action alignment on embedded hardware. Rather than proposing a new policy, safety controller, or HIL paradigm, \textit{VLA-HIL} focuses on evaluating the deployment of a fixed VLA policy: it couples physical inference hardware with simulated manipulation dynamics and jointly characterizes CPU/GPU frequency settings, inference latency, energy consumption, task reliability, motion smoothness, and collision-related outcomes. This evaluation complements existing HIL systems and inference-optimization approaches without claiming formal safety guarantees.


\section{Closed-Loop Simulation}

\subsection{System Architecture}\label{sec:hil_system}
\begin{figure}[ht]
    \centering
    \includegraphics[width=1\linewidth]{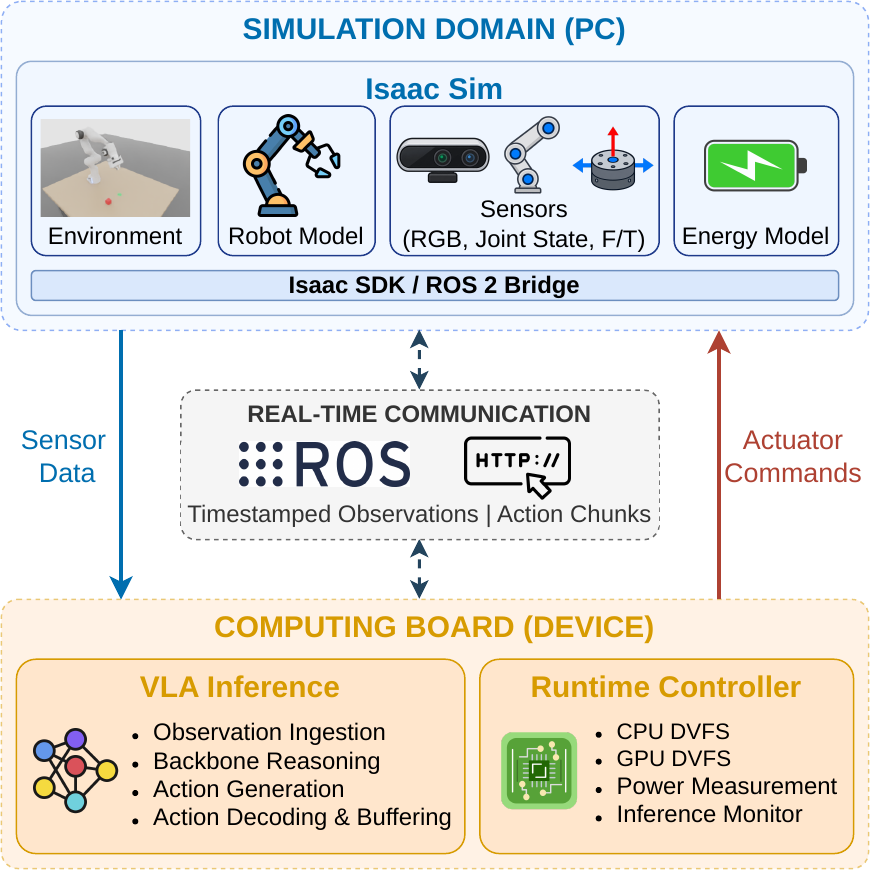}
    \caption{Architectural overview of \ac{VLA}-\ac{HIL} closed-loop simulation.}
    \label{fig:vla_hil_architecture}
\end{figure}

Fig.~\ref{fig:vla_hil_architecture} illustrates the architecture of \ac{VLA}-\ac{HIL}, which connects a physics-based simulation host to a physical embedded computing board through a closed perception--action loop.
The framework consists of three main components: the simulation host, the computing board, and the communication interface.

\noindent\textbf{Simulation Host:}
The simulation host employs NVIDIA Isaac Sim~\cite{nvidiaIsaacSim} to simulate robot dynamics, object interactions, and sensor feedback.
It comprises four modules:
\begin{itemize}
    \item \textit{Environment:} Defines tabletop manipulation scenarios, including objects, contact surfaces, and randomized initial conditions.
    \item \textit{Robot Model:} Simulates the robotic manipulator, including its arm joints, gripper, and interactions with the environment.
    Joint-position commands are applied through the simulated articulation.
    \item \textit{Sensor Simulation and Contact Monitoring:}
    Provides RGB images and measured joint positions for policy inference.
    Joint velocities, contact events, and collision forces are monitored within the simulator for motion and safety evaluation; they are not additional inputs to the deployed policy in this implementation.
    \item \textit{Energy Model:} Estimates actuation energy from simulated joint torques and angular velocities using the joint-power model
    described in Section~\ref{sec:energy_model}.
\end{itemize}

\noindent\textbf{Computing Board:}
The onboard platform is an NVIDIA Jetson Orin NX, which provides two functional modules:
\begin{itemize}
    \item \textit{VLA Inference:} Converts RGB observations, measured joint states, and task instructions into model inputs. SmolVLA generates an
    action chunk, which is postprocessed into absolute joint-position targets and returned to the simulation host.
    \item \textit{Runtime Configuration and Monitoring:}
    Configures CPU and GPU operating frequencies through \ac{DVFS} and monitors module input power using the INA3221 \texttt{VDD\_IN} rail.
    These settings enable controlled inference-latency and energy experiments; adaptive frequency optimization is not assumed.
\end{itemize}

\noindent\textbf{Communication Interface:}
The current implementation exchanges observations and action chunks between the simulator and Jetson Orin NX using an HTTP/JSON request--response protocol. Each request includes a $256\times256$ RGB image, nine measured joint positions, a natural-language task
instruction, and observation identifiers. 
The policy returns an action chunk containing 50 nine-dimensional joint targets, corresponding to a nominal $2.5$~s prediction horizon at the $20$~Hz control frequency.
The action queue and joint-command execution reside on the simulation host. 
In synchronous mode, the simulation waits for each inference response before advancing physics; in continuous mode, inference is asynchronous and physics can advance while previously available commands are executed. Expired action slots are discarded, and the
current robot position is held when no valid action is available.
Alternative transports, such as ROS~2/DDS or MAVLink, are potential extensions rather than protocols evaluated in the present experiments.

\subsection{Simulation Knobs and Extensions}
VLA-HIL provides configurable simulation and execution parameters to systematically evaluate VLA deployment
under different operating conditions.
At the simulation level, the framework supports task selection, randomized object initialization, task timeouts, and configurable contact thresholds. These parameters enable controlled evaluation of task performance and collision safety across different manipulation scenarios.

At the execution level, the framework supports synchronous and continuous inference modes, with configurable action chunk execution lengths and prefetch thresholds. 
Furthermore, CPU and GPU frequencies on the embedded platform can be independently adjusted through \ac{DVFS}~\cite{le2010dynamic}, enabling the investigation of computational resource constraints and their
effects on inference latency, energy consumption, and closed-loop performance.
The modular architecture can be further extended to incorporate different robot platforms, environmental conditions, and communication characteristics, including network latency and jitter.
Such extensions would enable broader evaluation of \ac{VLA} robustness and safety under diverse deployment conditions.

\subsection{Energy Modeling}\label{sec:energy_model}
To characterize the energy consumption of the VLA-controlled
robotic system, we consider both onboard computation and
robotic actuation. The total energy consumption over a
task execution interval $[t_0,t_f]$ is estimated as
\begin{equation}
    E_{\mathrm{total}} = \int_{t_0}^{t_f}
    \Bigl(
    P_{\mathrm{comp}}(t) +
    \sum_{j=1}^{J} P_{\mathrm{joint},j}(t)
    \Bigr) dt,
    \label{eq:total_energy}
\end{equation}
where $P_{\mathrm{comp}}$ denotes the power consumption of the onboard computing platform, $P_{\mathrm{joint},j}$
represents the estimated electrical power consumption of joint $j$, and $J$ is the number of robot arm joints.

\subsubsection{Computation Power}
Computational power is measured using the onboard power
monitoring interface of the embedded platform.
For the Jetson Orin NX, we use the INA3221 sensor to monitor the \texttt{VDD\_IN} power rail, which measures the total module input power, including the CPU, GPU, memory, and other onboard components.

\subsubsection{Robotic Actuation Power}
Robotic actuation power is estimated using joint torques and angular velocities obtained from the physics simulation.
For each revolute joint, we employ a simplified electrical power model:
\begin{equation}
    P_{\mathrm{joint},j}(t) =
    \frac{\max(0,\tau_j(t)\dot{q}_j(t))}{\eta_j}
    + \alpha_j \tau_j^2(t)
    + P_{0,j},
    \label{eq:joint_power}
\end{equation}
where $\tau_j$ and $\dot{q}_j$ denote the joint torque and angular velocity, respectively.
The parameter $\eta_j$ represents the effective mechanical efficiency, $\alpha_j$ characterizes torque-dependent electrical losses, and $P_{0,j}$ denotes the idle power consumption of the joint actuator. The model assumes no regenerative energy recovery.

\section{Experimental Evaluation}
\subsection{Experimental Setup}
\begin{figure}[ht]
    \centering
    \includegraphics[width=0.95\linewidth]{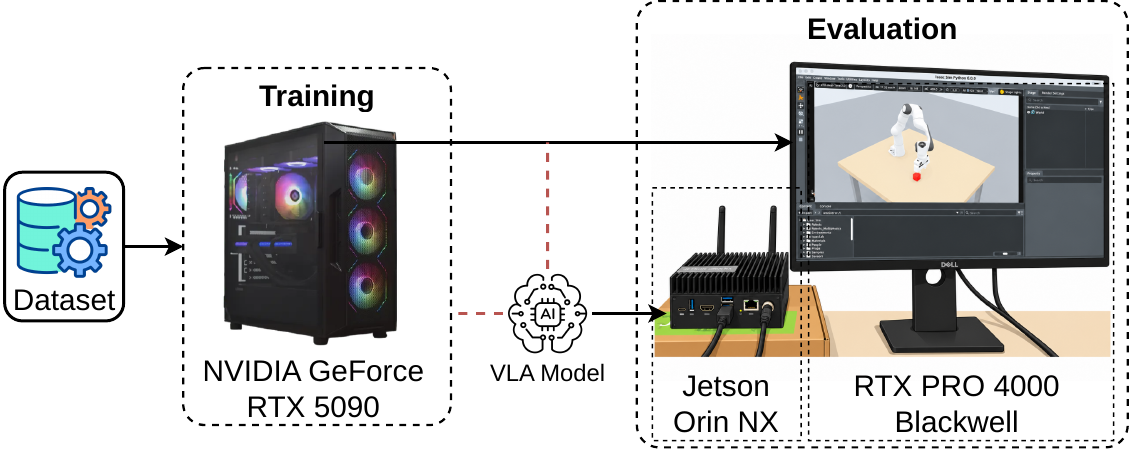}
    \caption{Experimental setup of the VLA-HIL framework, including model training, remote and edge inference, and closed-loop simulation.}
    \label{fig:experimental_setup}
\end{figure}

Fig.~\ref{fig:experimental_setup} illustrates the hardware configuration of the proposed VLA-HIL framework.
An NVIDIA GeForce RTX 5090 is used for model training and serves as the high-performance inference baseline, while an NVIDIA Jetson Orin NX is used for edge deployment.
The Jetson Orin NX features an 8-core Arm Cortex-A78AE CPU and an NVIDIA Ampere GPU with 1,024 CUDA cores and 32 Tensor Cores, alongside 16 GB of LPDDR5 memory.
The module supports 10, 15, and 25~W power modes.
An independent workstation equipped with an Intel Core Ultra 7 CPU and an NVIDIA RTX PRO 4000 Blackwell GPU hosts the simulation environment for closed-loop evaluation.

The simulation environment runs NVIDIA Isaac Sim 6.0. We use a Franka Panda~\cite{haddadin2022franka} manipulator with seven revolute joints and a two-finger gripper for tabletop manipulation.
The physics simulation runs at 60~Hz, while robot
joint commands are updated at 20~Hz.
The initial object positions are randomized within a predefined workspace, and the simulation is reset between episodes.
%
We adopt SmolVLA~\cite{shukor2025smolvla}, a compact \ac{VLA} model designed for computationally efficient robotic manipulation, whose lightweight architecture makes it suitable for investigating \ac{VLA} inference on resource-constrained embedded platforms.
Both the RTX 5090 and Jetson Orin NX execute the same fine-tuned SmolVLA checkpoint and interact with the simulation host through the closed-loop \ac{HIL} framework.
This enables a comparison of hardware-dependent inference performance and its impact on robotic task execution.

\begin{figure}
    \centering
    \includegraphics[width=1\linewidth]{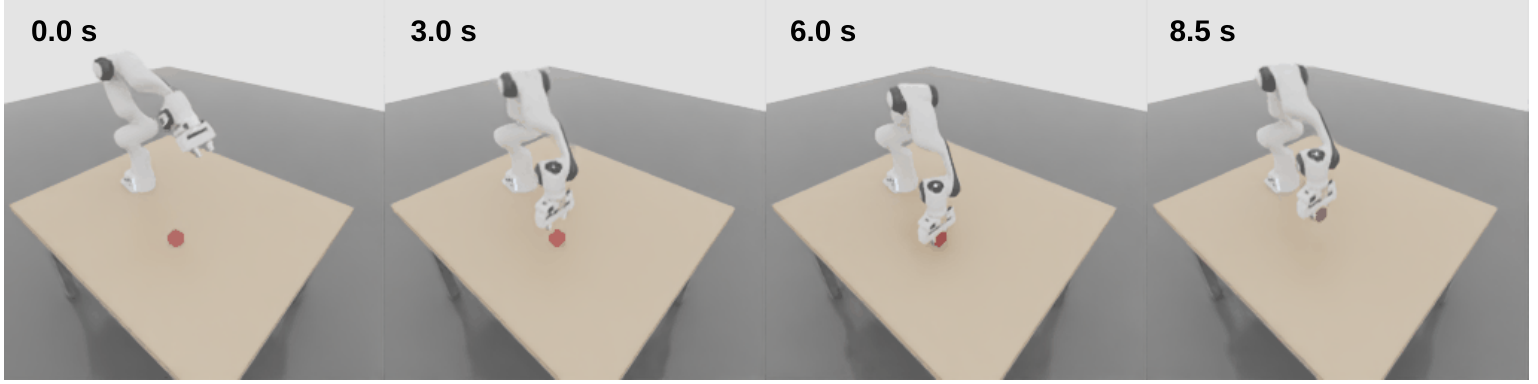}
    \caption{Example expert demonstration sequence for the grasping task in Isaac Sim.}
    \label{fig:training_grasp}
\end{figure}

\noindent \textbf{Tasks and Policy Training}
We consider two tabletop manipulation tasks: grasping and pushing.
The SmolVLA policy is fine-tuned on a LeRobot-formatted dataset comprising 80 expert demonstrations (14,850 frames at 20~Hz), generated by a scripted controller in Isaac Sim.
Each demonstration contains RGB observations, robot joint states, corresponding action targets, and natural-language task instructions.
The observations consist of a $256\times256$ RGB image and a nine-dimensional proprioceptive state, including seven arm joints and two gripper joints.
The policy predicts action chunks of 50 joint-position commands, corresponding to a 2.5~s prediction horizon at 20~Hz.
Fig.~\ref{fig:training_grasp} illustrates an example expert demonstration of the grasping task.

Training is conducted on a single NVIDIA RTX 5090 GPU for 5,000 optimization steps, using a batch size of 64 and a random seed of 7.
We employ the AdamW optimizer with a learning rate of $1\times10^{-4}$.
The vision encoder is frozen, while the action expert is fine-tuned.
The total training time is approximately 0.45 hours.
A single multi-task policy is trained and subsequently deployed on both inference platforms.
For each task and platform, we conduct 100 evaluation episodes across five independent evaluation seeds, with 20 episodes per seed and randomized initial object positions.
The same evaluation seeds are used across platforms to ensure a consistent comparison.
Task performance is assessed using the metrics defined in Section~\ref{sec:pre_metrics}.

\subsection{Experimental Results}
\noindent \textbf{Task-Level Performance:}
We first evaluate the closed-loop performance of SmolVLA
on two inference platforms: an NVIDIA GeForce RTX 5090
server and an NVIDIA Jetson Orin NX embedded board.
Both platforms execute the same fine-tuned policy and
interact with the same simulation environment.
For each task and platform, 100 episodes are conducted
across 5 evaluation seeds, with 20 episodes per seed
and randomized initial object positions.
Table~\ref{tab:task_performance} summarizes the
success rate (SR), inference latency (IL),
task completion time (TCT), and average joint jerk (AJJ).

The RTX 5090 achieves substantially lower inference
latency than the Jetson Orin NX. For grasping and pushing, the mean inference latency increases from 177.03 and 172.66~ms on the RTX 5090 to 858.34 and 844.84~ms on the Jetson Orin NX,
respectively, corresponding to approximately 4.9$\times$ higher latency on the embedded platform.
This difference is accompanied by a degradation in closed-loop task performance. The grasping success rate decreases from 67.0\% to 47.0\%, while the pushing success rate decreases from 45.0\% to 10.0\%, indicating that the performance gap varies across tasks.
The Jetson Orin NX also exhibits longer task completion times and higher AJJ values. For grasping, TCT increases from 9.89 to 11.21~s, while AJJ increases from 56.12 to
70.55~rad/s$^3$. Similarly, pushing TCT increases from 10.83
to 14.69~s, accompanied by an increase in AJJ from 49.10 to 68.87~rad/s$^3$.
These observations indicate slower and less smooth robotic execution under the evaluated embedded inference conditions.
Overall, the results demonstrate that hardware configurations with different inference performance can exhibit substantially different closed-loop task outcomes.
They also highlight the importance of evaluating inference efficiency together with robotic task performance, rather than relying solely on inference-level benchmarks.

\begin{table}[ht]
\centering
\caption{Closed-loop task performance comparison
between RTX 5090 and Jetson Orin NX inference.}
\label{tab:task_performance}
\setlength{\tabcolsep}{3.5pt}
\renewcommand{\arraystretch}{1.15}
\begin{tabular}{@{}lllll@{}}
\toprule
\textbf{Task}
& \textbf{SR (\%)} $\uparrow$
& \textbf{IL (ms)} $\downarrow$
& \textbf{TCT (s)} $\downarrow$
& \textbf{AJJ (rad/s$^3$)} $\downarrow$ \\
\midrule
\multicolumn{5}{c}{\textit{NVIDIA GeForce RTX 5090}} \\
\midrule
Grasping
& $67.0\pm6.7$
& $177.03\pm2.63$
& $9.89\pm0.94$
& $56.12\pm11.23$ \\
Pushing
& $45.0\pm7.1$
& $172.66\pm10.19$
& $10.83\pm0.81$
& $49.10\pm11.13$ \\
\midrule
\multicolumn{5}{c}{\textit{NVIDIA Jetson Orin NX}} \\
\midrule
Grasping
& $47.0\pm8.4$
& $858.34\pm1.56$
& $11.21\pm1.09$
& $70.55\pm14.96$ \\
Pushing
& $10.0\pm7.1$
& $844.84\pm3.32$
& $14.69\pm4.39$
& $68.87\pm11.42$ \\
\bottomrule
\end{tabular}
\end{table}

\begin{figure}[ht]
    \centering
    \includegraphics[width=0.95\linewidth]{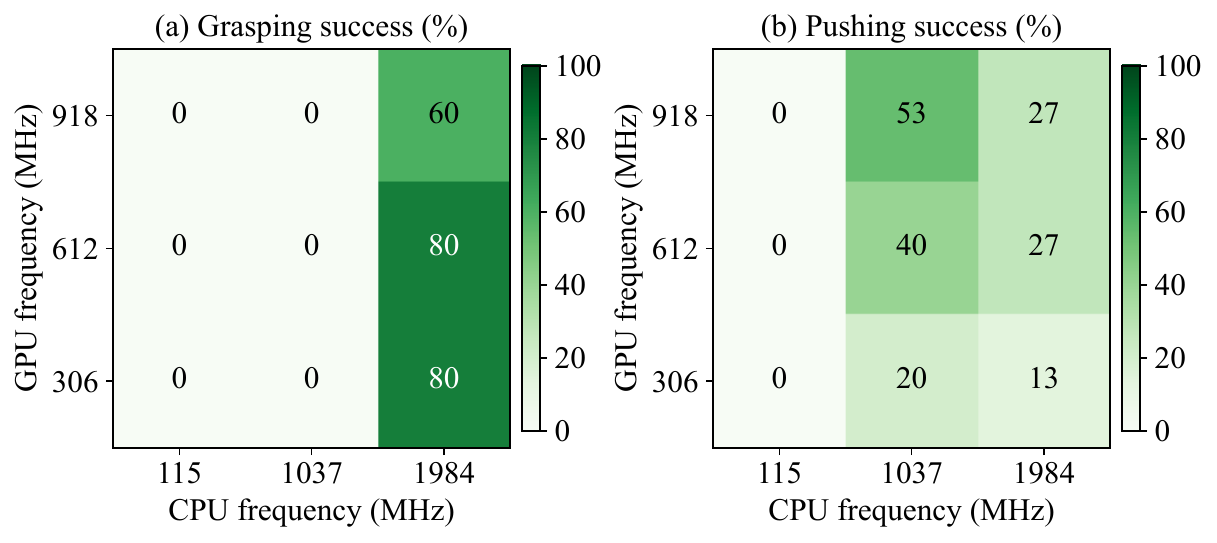}
    \caption{Task success rates of SmolVLA under different
    CPU-GPU frequency configurations on the Jetson Orin NX: (a) grasping and (b) pushing.}
    \label{fig:cl_success_by_task}
\end{figure}

Next, we investigate the impact of \ac{DVFS} on closed-loop task performance. For each of the 9 fixed-frequency configurations and the default governor, we conduct 15 episodes per task using identical initial task conditions.
Fig.~\ref{fig:cl_success_by_task} illustrates the resulting task success rates of SmolVLA under different CPU and GPU frequency configurations.
As shown in Fig.~\ref{fig:cl_success_by_task}(a), grasping performance is particularly sensitive to CPU frequency.
At the lowest CPU frequency of 115~MHz, no successful
episodes are observed, regardless of GPU frequency.
Increasing the CPU frequency to 1037~MHz still results
in a 0\% success rate, whereas at 1984~MHz, grasping
achieves success rates of 80\%, 80\%, and 60\% across
the three GPU configurations.
In contrast, pushing exhibits a different sensitivity
to CPU and GPU frequencies, as shown in
Fig.~\ref{fig:cl_success_by_task}(b).
At 1037~MHz CPU frequency, increasing the GPU frequency
from 306 to 918~MHz improves the observed success rate
from 20\% to 53\%.
However, at 1984~MHz CPU frequency, the success rate
varies between 13\% and 27\%, without a consistent
improvement at higher GPU frequencies.
This non-monotonic behavior suggests that increasing
computational resources does not necessarily improve closed-loop performance across different tasks.

Overall, the results reveal task-dependent sensitivity
to hardware operating conditions.
While higher CPU frequencies generally benefit grasping
under the tested configurations, pushing exhibits a more complex relationship between computational resources and task success.
These findings highlight the importance of evaluating
\ac{DVFS} configurations through closed-loop robotic execution rather than relying solely on inference-level performance.

\begin{figure}[ht]
    \centering
    \includegraphics[width=0.95\linewidth]{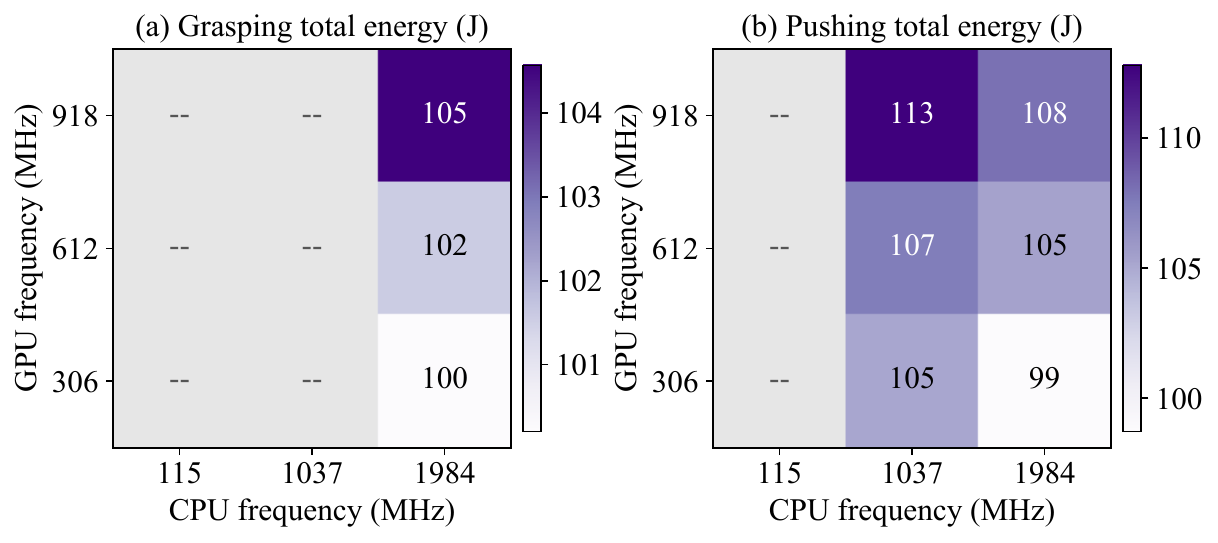}
    \caption{Average total energy consumption of successful episodes under different CPU-GPU frequency configurations: (a) grasping and (b) pushing. Gray cells indicate configurations without successful episodes.}
    \label{fig:fig_total_energy_success}
\end{figure}

\noindent \textbf{Energy Consumption:}
Fig.~\ref{fig:fig_total_energy_success} presents the total energy consumption of successful task executions under different CPU-GPU frequency configurations. The default governor achieves mean total energy consumption of 96~J and 98~J for grasping and pushing, respectively.
For grasping, successful executions are observed only at the highest CPU frequency of 1984~MHz.
As shown in Fig.~\ref{fig:fig_total_energy_success}(a), increasing the GPU frequency from 306 to 918~MHz increases the average total energy from 100 to 105~J.
However, the corresponding task success rate does not improve consistently, remaining at 80\% for 306 and 612~MHz before decreasing to 60\% at 918~MHz.
This indicates that higher GPU frequency does not necessarily provide additional benefits in either task reliability or energy consumption.
For pushing, Fig.~\ref{fig:fig_total_energy_success}(b) shows a different trend. At 1037~MHz CPU frequency, increasing GPU frequency from 306 to 918~MHz increases average total energy from 105 to 113~J, while task success improves from 20\% to 53\%.
At 1984~MHz CPU frequency, the lowest observed average energy is 99~J at 306~MHz GPU frequency, increasing to 108~J at 918~MHz.
Nevertheless, the task success rates remain relatively
low, ranging from 13\% to 27\%.

These results demonstrate that the relationship between computational resources, task reliability, and energy consumption is task-dependent.
In particular, configurations with higher task success rates may incur greater energy consumption per successful execution.
Therefore, energy efficiency and task reliability should be evaluated jointly when selecting hardware operating configurations for closed-loop \ac{VLA} deployment.

\section{Conclusion}
In this paper, we presented \textit{VLA-HIL}, a closed-loop \ac{HIL} framework for hardware-aware evaluation of
\ac{VLA} models on resource-constrained embedded platforms.
The framework integrates physical embedded computing
hardware with physics-based robotic simulation, enabling
joint evaluation of inference efficiency, energy consumption, and closed-loop task performance.
We evaluated \textit{VLA-HIL} using SmolVLA on grasping
and pushing tasks in NVIDIA Isaac Sim, with inference
executed on an NVIDIA Jetson Orin NX.
Experimental results reveal substantial differences in
inference latency, task success rates, and energy consumption across CPU and GPU frequency configurations.
Future work will investigate adaptive resource management
and latency-aware action scheduling to improve the
energy efficiency and reliability of embedded
\ac{VLA}-based robotic systems.

\section*{Acknowledgment}
The authors used ChatGPT to improve the language and grammar
throughout this manuscript.
The authors reviewed and edited the content as needed and take full responsibility for the accuracy and integrity of this publication.
This work has been financially supported by the Academy of Finland funded projects 357220 - DOMINIC (Developmental Multi-Robot Systems in Cognitive Manufacturing), and by Neles Oy 30 Years Foundation.

\bibliographystyle{IEEEtran}
\bibliography{reference}

\end{document}